\documentclass[journal]{IEEEtran}

\usepackage{iftex}
\ifXeTeX
  \usepackage{fontspec}
\fi
\usepackage[nocompress]{cite}
\usepackage{amsmath,amssymb,amsfonts}
\usepackage{graphicx}
\usepackage{booktabs}
\usepackage{multirow}
\usepackage{array}
\usepackage{xcolor}
\usepackage[hyphens]{url}

\newcommand{\cmd}[1]{#1^{\mathrm{cmd}}}
\newcommand{\Fr}[1]{\mathcal{F}_{\mathrm{#1}}}
\newcommand{\Crr}{C_{\mathrm{rr}}}
\begin{document}
\bstctlcite{IEEEexample:BSTcontrol}

\title{Equipment-Aware Whole-Body Learning for Humanoid Maneuvering of Nonholonomic Wheeled Equipment}
\author{Mingyu Wu, Xueyan Oh, and U-Xuan Tan%
\thanks{All authors are with the Singapore University of Technology and Design.}}
\markboth{}{}

\maketitle
\begin{abstract}
Hospitals and industrial facilities use manually operated wheeled
equipment to move people and supplies. A humanoid could use existing
handles for transport if it can guide the equipment accurately through
confined spaces. Steering around a fixed axle requires the robot to
apply a turning moment while stepping with the handle. We propose
equipment-aware whole-body learning, in which the robot interacts
physically with simulated equipment and receives rewards for tracking
its motion. The deployed policy follows equipment commands using
robot-side observations and grasp inputs, without equipment-motion
feedback. The training model combines a single ground contact per
wheel with load-proportional rolling resistance.
Across 48 simulation conditions, the policy raised success at the
primary threshold from 7.0\,\% for the best-performing external
baseline to 70.0\,\%. On a physical wheelchair, mean absolute
heading change was about 92\,\% lower than for the external baseline.
Wheel-model ablations showed improved turn tracking with the combined
model. The turn-tracking benefit carried over to an industrial trolley
using the wheelchair policies without fine-tuning.
\end{abstract}

{\renewcommand{\abstractname}{Note to Practitioners}%
\begin{abstract}
Hospitals and industrial facilities use wheelchairs and trolleys to
move people, materials, and supplies. A general-purpose humanoid could
maneuver such equipment using its handles as part of a larger navigation
or manipulation task, reducing the need for dedicated transport
infrastructure. To guide a trolley through a doorway or position it beside
a workstation, the robot must respond promptly to steering commands
and avoid drift or abrupt changes in direction. We train a humanoid
with the equipment in simulation so it can coordinate its steps and
hand forces. Training with a single ground contact per wheel and
load-dependent rolling resistance improved steering accuracy on a
physical wheelchair. The improvement in turn tracking also carried
over to an industrial trolley without retraining.
These trials show why maintaining forward speed alone is insufficient.
Heading and turn tracking also matter when guiding equipment through
confined spaces. We also explored integration with an existing autonomous
navigation framework in a preliminary demonstration. The tracking
evaluations used unoccupied equipment on level floors with
operator-initialized grasps and scripted velocity commands.
\end{abstract}}


\begin{figure}[t]
  \centering
  \includegraphics[width=\columnwidth]{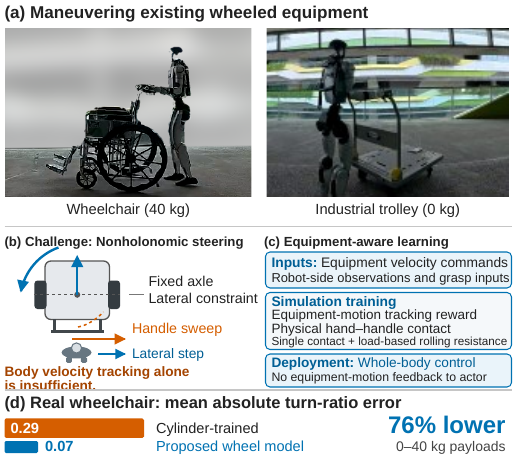}
  \caption{Humanoid maneuvering of nonholonomic wheeled equipment.
  (a)~A Unitree G1 maneuvers a loaded wheelchair and an industrial
  trolley. (b)~The humanoid steps with the handle as it sweeps sideways.
  (c)~Equipment-aware training uses simulated interaction and
  equipment-motion rewards. The learned policy deploys without
  equipment-motion feedback. (d)~The proposed wheel model reduces
  wheelchair turn-ratio error relative to cylinder training.}
  \label{fig:teaser}
\end{figure}

\section{Introduction}\label{sec:intro}

\IEEEPARstart{H}{ospitals} and industrial facilities rely on manually
operated wheeled equipment to transport people, materials, and supplies.
Wheelchairs and industrial trolleys are designed to be guided by a person
walking behind a handle (Fig.~\ref{fig:teaser}(a)). A humanoid can use this interface in spaces
designed for human operators, which could reduce the need for substantial
equipment or infrastructure changes. A general-purpose robot could also
combine transport with approaching the equipment, opening a door, or
handling an item at the destination. Model-based robots have demonstrated
wheelchair pushing~\cite{sakata2004wheelchair,nozawa2011wheelchair} and
patient-transfer equipment handling~\cite{rhpfriends2025}.

For a doorway approach or docking maneuver, heading drift reduces
clearance and an inaccurate turn can leave the equipment misaligned. Forward-speed and yaw-rate tracking at the
equipment gives a navigation system a way to command these motions.
Yet the fixed wheels of a wheelchair or trolley constrain sideways
motion. As the equipment yaws about its axle, the handle sweeps sideways.
The humanoid must apply a turning moment and step with the handle
(Fig.~\ref{fig:teaser}(b)).
Tracking the robot's own velocity therefore provides only part of the
control needed. A force-adaptive walking policy can tolerate external
loads, and a separate command mapping can account for this
geometry~\cite{zhang2026falcon,thor2025,hulk2026}. Even with this mapping,
the resulting equipment motion depends on contact forces and how the
robot responds to them. Simulating the equipment during training lets the
policy learn from its effect on platform
motion~\cite{hulk2026,li2026haic,rickshaw2026,yu2026bopi}. The wheel
contacts and rolling resistance shape that interaction. Cylindrical
collision shapes and joint damping are common
choices~\cite{li2026haic,das2026partial}. To understand how these choices
affect the learned policy, we need to measure how closely the
equipment follows the commanded motion.

We propose equipment-aware whole-body learning. In simulation, the
robot interacts with the handle through frictional contact and learns
from equipment-velocity tracking rewards. At deployment, it follows
the desired equipment command using robot proprioception and grasp
inputs. The training model uses a single ground contact per wheel to
avoid the opposing friction forces that separated rim contacts can
generate during yaw. Rolling resistance scales with wheel load. The training setup is summarized in Fig.~\ref{fig:teaser}(c).
We compare the learned policy with the Unitree vendor controller and
released FALCON, both with and without feedforward in simulation. We
also test how wheel modeling affects maneuvering and observe lower
turning error on the wheelchair with the proposed wheel model
(Fig.~\ref{fig:teaser}(d)).

\begin{samepage}
\begin{enumerate}
  \item We develop an equipment-aware whole-body learning framework
  that uses physical hand--handle interaction and equipment-velocity
  rewards in simulation to coordinate stepping and steering. The
  deployed policy requires no equipment-motion feedback.
  \item We combine single-point ground contact with load-proportional
  rolling resistance and use controlled simulation ablations to
  examine how these choices affect learned maneuvering, separately
  and in combination.
  \item We compare equipment-level tracking across controllers,
  maneuvers, and payloads in simulation and on hardware. The
  matched hardware comparison shows improved turn tracking on both
  a wheelchair and an industrial trolley without policy fine-tuning.
\end{enumerate}
\end{samepage}

\section{Related Work}
\label{sec:related}

\subsection{Robotic Maneuvering of Wheeled Equipment}
Model-based humanoid pushing can account for hand reaction forces in
the zero-moment-point reference~\cite{harada2003pushing,takubo2005pushing}.
This principle has been applied to
wheelchairs~\cite{sakata2004wheelchair,nozawa2011wheelchair}, while hand
admittance has been used to move a patient-transfer
device~\cite{rhpfriends2025}. Learning-based approaches have extended
these demonstrations to teleoperated wheelchair
pushing~\cite{thor2025}, cart handling~\cite{hulk2026,xiao2025kinematics,li2026haic},
and wheeled gantries~\cite{li2026flore}. Most of these evaluations
emphasize task success or robot motion. Equipment-centered measures
include rickshaw speed from a wheel-mounted inertial
sensor~\cite{rickshaw2026} and final pose error for a shopping
cart~\cite{yu2026bopi}. Force-aware control has also been demonstrated
on a caster trolley with loads up to 30\,kg, using measured cart
heading as a policy input~\cite{zou2026forpc}.

A model-based ballbot has tracked wheelchair velocities across different
loads~\cite{dai2024wheelchair}, and a humanoid box-pushing study compared
torso pitch between simulation and hardware~\cite{zhuang2026pushmimic}.
We focus on learned humanoid maneuvering and examine how training choices
affect equipment forward speed, heading, and turn tracking across
directions and payloads.

\subsection{Learning-Based Humanoid Loco-Manipulation}
Whole-body learning can coordinate stepping and arm motion through
a common motion reference. HumanPlus learns to shadow human body and
hand motion, then uses the resulting demonstrations to train task
policies~\cite{fu2025humanplus}. OmniH2O uses kinematic pose as an
interface for whole-body teleoperation and learning from
demonstration~\cite{he2025omnih2o}. Models can also supply motion
references when sustained contact is important. On a quadruped with
an arm, guided reinforcement learning uses a task-specific trajectory
from an optimizer to coordinate locomotion and manipulation in
multi-contact tasks~\cite{sleiman2025guided}. These approaches
illustrate how learned coordination can serve different tasks
through references or demonstrations.

A force-adaptive controller offers a complementary interface for
physical interaction. FALCON trains a whole-body policy to follow
body-velocity commands under abstract end-effector
forces~\cite{zhang2026falcon}. Other approaches use opposing torso
forces~\cite{xiao2025kinematics} or randomized end-effector
disturbances~\cite{thor2025}, and force-adaptive control can support
visual box pushing~\cite{hu2026vofa}. The body-command interface
supports reuse, while wheeled equipment requires a mapping that
accounts for the motion of the handle around its fixed axle.
Wheelchair and cart studies have used released FALCON weights and
reported task completion~\cite{thor2025,hulk2026}.

Object-conditioned approaches bring the manipulated object into the
control problem. HAIC uses a dynamics-aware world model for humanoid
object interaction~\cite{li2026haic}, while BOPI plans around the
constraints of a nonholonomic shopping cart~\cite{yu2026bopi}.
These studies motivate measuring the equipment's response throughout
the maneuver. Completion and final pose give limited information about
how closely equipment follows forward and turning commands. Our study examines how simulated interaction at the handle and wheels
can support equipment-level tracking, and tests the effect of wheel
geometry and resistance within the same learning framework.

\subsection{Wheel--Ground Modeling for Sim-to-Real Transfer}
For policies trained with the platform present, contact and resistance
affect the motion from which the policy learns. Work in legged
locomotion shows that actuator dynamics and latency can affect
transfer~\cite{hwangbo2019learning,tan2018simtoreal}. Contact and friction
also differ across physics engines~\cite{erez2015simulation}, and a
simpler simulation can sometimes yield better transfer
~\cite{truong2022rethinking}. Comparisons of simulator scores with physical
results offer one way to assess this dependence in navigation and
manipulation~\cite{kadian2020sim2real,li2025simpler}.

Wheelchair studies measure rolling resistance at the drive wheels and
casters~\cite{kwarciak2009rolling,wilsonjene2023rolling} and describe
additional tire and caster scrub during turns
~\cite{lin2014wheelchair,misch2020turning}. Learned pushing and pulling
systems often model rolling resistance as damping
~\cite{li2026haic,das2026partial} or randomize a rolling-resistance
coefficient~\cite{rickshaw2026}. We vary the wheel contact geometry
and the way resistance scales with load, then use platform motion on
hardware to assess the resulting policies.

\section{Problem Formulation}
\label{sec:problem}

\subsection{Nonholonomic Wheeled Platforms}
\label{sec:problem:platform}
We consider rigid platforms, such as wheelchairs and flat carts, with
two coaxial \emph{fixed} wheels at the handle end, two \emph{swivel casters}
at the far end and a push bar behind the fixed
wheels~\cite{aguilera2023cart,aguilera2023control}.
In the platform frame $\Fr{C}$ ($x$ forward, $y$ left), $(u,v,r)$ are the
forward, lateral and yaw velocities of the origin $O_c$, a distance $d$ ahead
of the rear-axle midpoint $A$.
Assuming no lateral slip at the fixed wheels, the axle midpoint has zero
sideways velocity. At the reference point ahead of the axle, however,
a yaw rate produces a lateral component proportional to the offset:
\begin{equation}
  v_A = v - r\,d = 0 \quad\Longrightarrow\quad v = r\,d .
  \label{eq:nonholonomic}
\end{equation}
The swivel casters contribute rolling resistance without adding a fixed
lateral constraint. Steering requires a yaw moment about $A$.
The robot supplies it at the bar, a distance $\ell$ behind the axle, by an
outer push and an inner pull of the two hands and by a lateral bar force.
In a turn in place the platform rotates about $A$, so the bar moves sideways
at $-r\ell$ and the robot must follow it.

\subsection{Robot, Hands and Observations}
\label{sec:problem:robot}
The robot is a Unitree G1~\cite{unitreeg1} with 29 position-controlled body
joints and two dexterous hands.
On the bar each hand forms a hook: the palm takes pushing, but pulling relies
on the curled fingers.
The inner pull thus depends on finger closure and friction.
The policy observes onboard proprioception (pelvis inertial measurement unit, joint states,
previous action), the platform velocity command, the hand positions along the bar from
forward kinematics, the configured hand span, finger closure, and two
operator flags (grip and hand side).
It does not observe the platform's pose or velocity, the payload, the wheel
parameters or the hand--bar forces.

\subsection{Task and Scope}
\label{sec:problem:task}
The fixed-axle constraint leaves forward speed and yaw rate as independent
commands. Given a platform velocity command $(\cmd{u},\cmd{r})$ at $O_c$ from an operator, the robot pushes
with both hands. Tracking is defined at the platform reference point.
The evaluated commands span forward speeds from $-0.3$ to 0.5\,m/s and yaw
rates up to $\pm0.5$\,rad/s, including turns in place ($\cmd{u}=0$).
Success in simulation requires that the platform tracks every scored segment
without a fall or long hand detachment (Sec.~\ref{sec:system:simprotocol}).
The payload is a rigid mass of 0--150\,kg in simulation and 0--40\,kg on
hardware; no person is seated.
Floors are level; steps and door thresholds were neither trained nor
evaluated.

\section{Methodology}
\label{sec:method}

\begin{figure*}[t]
  \centering
  \includegraphics[width=\textwidth]{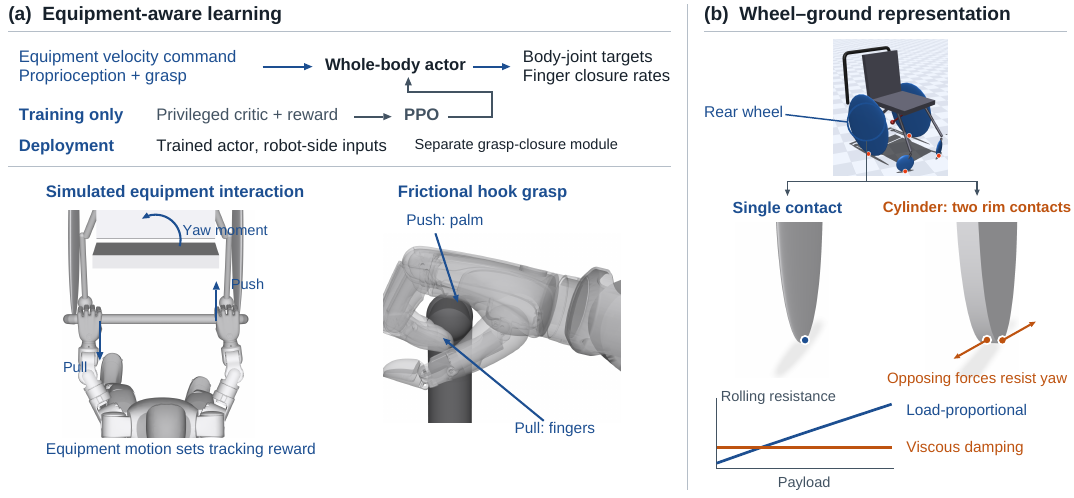}
  \caption{Policy training, deployment, and simulated wheel contacts. (a)~The actor uses the
  equipment command and robot-side inputs. The critic receives
  privileged information during PPO training. Simulated interaction
  produces the equipment motion used for the tracking reward.
  Finger-rate outputs are used with learned closure. A separate module
  holds the fingers closed on hardware.
  (b)~The rear-wheel views show the simulated ground contacts.
  Arrows illustrate how opposing rim forces resist yaw. The curves
  show how the rolling terms vary with load at 0.4\,m/s.}
  \label{fig:method}
\end{figure*}

Equipment-aware learning rewards the motion produced by the robot's
steps and forces at the handle (Fig.~\ref{fig:method}). The simulated
wheel contacts and rolling resistance affect how the equipment moves
under those forces, which in turn changes the tracking reward. The
actor receives the desired equipment velocity, robot proprioception,
and grasp inputs. It outputs body-joint position offsets and finger
closure rates. We train in MuJoCo~\cite{todorov2012mujoco} with proximal
policy optimization (PPO)~\cite{schulman2017ppo}. The asymmetric critic
also receives simulated equipment pose and velocity during training.
The deployed actor uses its robot-side inputs and the command.

\subsection{Simulated Hand--Handle Interaction}
\label{sec:method:loop}

During pushing episodes, the simulated platform includes its wheels, payload,
and push bar. Tracking the platform's twist in the reward couples the
robot's gait to the equipment motion. To turn, the outer hand can push with
the palm while the inner hand pulls with the curled fingers. The wrench
each hand can transmit depends on the contact geometry, friction, and
finger torque limits. The bar can slip from the hook grasp without any
prescribed attachment or slip rule. In a simulated grasp bench with a
25\,mm bar, the measured holding limits were at least 400\,N in push
(the test cap), 160\,N in pull, and 0.5\,N\,m about the bar axis.

We randomize hand--bar friction ($\mu$ from 0.5 to 1.2), bar diameter
(15--35\,mm), and finger torque limits so that training exposes the actor
to different grasp conditions. Under \emph{learned grasp closure}, the actor commands each hand's
closure rate, limited to $1.2\,\mathrm{s}^{-1}$, with closure clipped
to $[0,1]$. Under \emph{fixed grasp closure}, the finger commands stay
at the closed setting while the hands interact with the handlebar
through frictional contact. The bar can still slip from the hands.

\subsection{Wheel--Ground Model}
\label{sec:method:wheel}

To teach the robot how much effort is required to steer and advance the
platform, the simulator must represent both the moment that resists
yaw and the force that resists rolling. We control these effects through
the contact geometry and the resistance law.

A rigid cylinder captures wheel radius and width with a standard collision
primitive, without simulating tire deformation. The steering resistance
also depends on how the solver discretizes its contact with the floor.
MuJoCo represents a cylinder resting on a plane with two discrete rim
contacts (Fig.~\ref{fig:method}(b)). When the platform yaws, the two
contact points require different velocities along the rolling
direction. Since they belong to the same wheel, they can slide in
opposite directions, generating friction forces that form a couple
opposing yaw. This effect depends on the wheel load and friction and
occurs in arcs as well as in turns in place. We use a thin ellipsoid
for each wheel and caster. Its single floor contact removes that
two-point couple. This modeling choice omits torsional scrub at
the contact patch of a real tire~\cite{misch2020turning,lin2014wheelchair}.

Rolling resistance also changes with the load supported by each wheel
~\cite{kwarciak2009rolling,wilsonjene2023rolling}. We use a Coulomb
rolling resistance force proportional to the static wheel load.
Multiplying by wheel radius converts this force to the torque
magnitude at rolling joint $i$:
\begin{equation}
  \tau_{\mathrm{rr},i} = \Crr{}\, W_i\, R_i ,
  \label{eq:rr}
\end{equation}
where $W_i$ is the static wheel load, $R_i$ is the wheel radius, and
$\Crr{}$ is the dimensionless rolling resistance coefficient. The model
also includes a viscous bearing term of 0.5\,N\,s/m per wheel.
We draw $\Crr{}$ per world from $U(0.008,0.03)$ in training and evaluation,
with a nominal value of 0.015.

In the alternative model, a per-world scale factor multiplies the wheel
joint damping, whose force depends on speed and is independent of load.
At 0.4\,m/s, this damping is 3.85 times the nominal $\Crr{}W$ of the empty
wheelchair and 0.33 times that value at a 150\,kg payload. A policy can
therefore encounter greater effort when moving an empty platform and
less effort under a heavy payload than in the load-proportional model.
We change both the contact geometry and resistance for the principal
cylinder-trained comparison and vary them separately in the
20,000-iteration simulation ablations.

\subsection{Policy}
\label{sec:method:policy}

The actor observes five frames of 108 values. Each frame holds
the base angular velocity, the projected gravity, the command, the positions
and velocities of the 29 joints, the last action, two operator flags (grip
and hand side), the hand positions along the bar, the usable hand span and
the two closures.
The actor receives no measured equipment pose or velocity, payload,
contact force, or attachment flag. The critic is asymmetric~\cite{pinto2018asymmetric}: it also receives
privileged quantities such as the pelvis velocity, hand contact forces, the
platform's pose and velocity, and the payload.
The 31 actions are 29 joint-position offsets, used as proportional--derivative (PD) targets, and two
closure rates, issued at 50\,Hz.
The actor and critic each have hidden layers of 512, 256, and 128 units
with exponential linear activations. The critic uses five frames of
144 values. They are
trained on 4096 parallel environments in MuJoCo Warp~\cite{mujocowarp} on
a GPU with 24 policy steps per environment per iteration and evaluated
in MuJoCo on a CPU.

\subsection{Training}
\label{sec:method:training}

To expose the policy to different equipment, we vary wheel size, platform
geometry, and payload across training environments. In 30\,\% of the simulated worlds (parallel
environments) the platform is a wheelchair (rear wheel radius
0.25--0.31\,m, payload 0--80\,kg); the remaining worlds use flat carts and platforms sampled from the general geometry range
with rear wheel radii of 0.08--0.31\,m.
Payloads span 0--150\,kg, sampled toward light loads (median about 50\,kg),
and 15\,\% of the non-wheelchair worlds are heavy turning worlds with
80--150\,kg.

During equipment tracking, we define the forward and yaw-rate errors at
$O_c$ as $e_u=\cmd{u}-u$ and $e_r=\cmd{r}-r$. The corresponding rewards are
\begin{equation}
  R_{\mathrm{lin}} = 1.5\exp\!\left(-\frac{e_u^2+v^2}{\sigma_u^2}\right)
  -0.5\left(|e_u|+|v|\right),
  \label{eq:reward-linear}
\end{equation}
\begin{equation}
  R_{\mathrm{ang}} = 1.8\exp\!\left(-\frac{e_r^2}{\sigma_r^2}\right)
  -0.2|e_r|,
  \label{eq:reward-angular}
\end{equation}
where $\sigma_u=0.25$\,m/s and $\sigma_r=0.25$\,rad/s.
Exponential velocity tracking follows a common locomotion reward
form~\cite{rudin2022learning}. The $L_1$ terms continue to penalize
errors as the exponential terms approach zero. Penalizing lateral speed at $O_c$ can also penalize a turn that
tracks the yaw command, because
Eq.~\eqref{eq:nonholonomic} couples $v$ and $r$.
The 35 active terms also shape attachment, penalize slip, tilt
and acceleration, and regularize locomotion.

To vary the conditions under which the policy must maintain the grasp,
we randomize contact and system parameters. Foot--ground friction (0.4--1.0),
wheel friction (0.5--1.4), robot and sensor parameters, an actuator delay and
external pushes are randomized~\cite{tobin2017domain,rudin2022learning}.
The actuator delay is drawn uniformly over 0--5 physics steps
of 4\,ms per episode. The nominal command ranges are
$[-0.4,1.0]$\,m/s and $[-0.5,0.5]$\,rad/s, resampled every 10\,s.
Besides two-handed pushing, training contains walking without the platform,
one-hand pushing and re-grasping after a hand is forced open.
A training episode lasts up to 20\,s. Early termination includes pelvis
height below 0.40\,m, torso tilt above 0.7\,rad, platform tilt above
0.2\,rad, platform height outside 0.30--0.60\,m, platform speed above
1.8\,m/s, platform yaw-rate magnitude above 5.0\,rad/s, or numerical
divergence.

We train for 36,000 iterations (36k) in three stages: a base
stage (0--20k), a refinement stage with a fixed low learning rate and
annealed policy noise (20k--28k), and a disturbance stage (28k--36k) that
adds a policy-step action delay, small commands and, in part of the
episodes, an equivalent slope (a horizontal force on every body on a level
floor).

We train the proposed and cylinder-trained policies with three seeds
each. The four 20,000-iteration wheel-model variants use the same three
training seeds. We selected the
first matched pair of 36,000-iteration policies for hardware before
comparing their performance.

\section{Deployment and Evaluation Protocols}
\label{sec:system}

\subsection{Controller Deployment}
\label{sec:system:deploy}

On hardware, an operator initializes the grasps and a separate
module holds the fingers closed. The actor uses a configured hand-span input of 0.42\,m for
the wheelchair and 0.48\,m for the trolley and sends body targets at
50\,Hz. The runtime limits linear and angular acceleration to
0.20\,m/s$^2$ and 0.40\,rad/s$^2$ when speeding up, and to
0.40\,m/s$^2$ and 0.60\,rad/s$^2$ when slowing down. Both learned
policies use the same safeguards, including grip confirmation, a
command timeout, a hand-slip hold, and a latched emergency stop.

The adapted Unitree and FALCON baselines in simulation and FALCON + FF
on hardware use the same kinematic mapping.
Kinematic feedforward (FF) maps equipment forward speed $v^e$ and yaw
rate $\omega^e$ to pelvis velocity commands using the offset from the
fixed axle:
\begin{equation}
(v_x^b,v_y^b,\omega^b)=(v^e-\omega^e y_P,-\omega^e L,\omega^e).
\label{eq:ff}
\end{equation}
With forward and left positive and positive yaw turning left, the
pelvis offset is $(-L,y_P)$, where $L$ is the distance behind the axle.
FF accounts for the geometry of steering and uses neither a dynamic
model nor equipment-motion feedback. This mapping allows for
setup-specific offsets and command limits. The proposed actor takes
the equipment velocity command as input. Deployment requires neither
this transform nor estimation or feedback of equipment motion.

On hardware, FALCON + FF uses the released policy. Its hands were
strapped to vertical grips, and the hand-slip hold was inactive.

\subsection{Simulation Protocol}
\label{sec:system:simprotocol}

The evaluation uses the single-contact reference simulator and 48
standard two-handed conditions. The tests cross two platforms
(wheelchair and flat cart), four payloads (0, 40, 80, and 150\,kg),
and six maneuvers. The commands are straight travel (0.5\,m/s for 5\,s),
left and right arcs (0.4\,m/s and $\pm0.4$\,rad/s for 6\,s), left and
right turns in place ($\pm0.5$\,rad/s for 5\,s), and reverse
($-0.3$\,m/s for 4\,s). Each checkpoint uses the same 48 openings per
condition from two evaluation seeds.

For the adapted baselines, we use the kinematic mapping in
Eq.~\eqref{eq:ff}. We compute the mean absolute errors (MAEs) in equipment
forward speed and yaw rate over the final two-thirds of the commanded
motion. On turns, the episode
turn-ratio error is $|\rho-1|$, where $\rho$ is the signed mean yaw
rate divided by its command. We average valid completed trials
within conditions and weight conditions equally. The reported mean
turn-ratio error $E_r$ uses the four turning maneuvers.

Success rate (SR) uses all attempts. A trial must avoid termination and
equipment loss, maintain attachment at the end, and avoid any intended
hand release lasting at least 0.5\,s. Both MAEs must be strictly below
0.10\,m/s and 0.10\,rad/s under the primary criterion, or below
0.15\,m/s and 0.15\,rad/s in the sensitivity analysis. FALCON uses
vertical grips and its original 6\,cm detachment distance, while the
hook grasp uses 4\,cm.

\subsection{Hardware Protocol}
\label{sec:system:hwprotocol}

We evaluated tracking accuracy using five trials per condition.
FALCON + FF used Eq.~\eqref{eq:ff} during hardware trials. The robot
pushed unoccupied equipment on level floors. It traveled
straight at 0.30\,m/s for 13\,s, turned in place at
$\pm0.50$\,rad/s for 10\,s, and followed arcs at 0.30\,m/s and
$\pm0.30$\,rad/s for 10\,s.

For straight travel, we integrate yaw rate from command onset to
2\,s after the command ends. Positive heading changes are to the left.
During the command plateau, after skipping its first second, sway
is the standard deviation of detrended heading, and the turn ratio
$\rho$ is the mean yaw rate divided by its command. We average
$|\rho-1|$ within each turning condition and weight conditions equally.

\section{Simulation Experiments}
\label{sec:sim}

\begin{table*}[t]
\centering
\caption{Controller comparison across 48 two-handed simulation conditions. FF is kinematic feedforward. The proposed policy uses fixed grasp closure. Bold marks the best value in each column.}
\label{tab:sim_controllers_1201}
\small
\setlength{\tabcolsep}{3.5pt}
\begin{tabular}{@{}lrrrrr@{}}
\toprule
Method & Linear MAE (m/s) $\downarrow$ & Angular MAE (rad/s) $\downarrow$ & $E_r\downarrow$ & SR (0.10) (\%) $\uparrow$ & SR (0.15) (\%) $\uparrow$ \\
\midrule
Unitree vendor controller & 0.175 & 0.312 & 1.003 & 1.9 & 6.5 \\
Unitree vendor controller + FF & 0.176 & 0.260 & 0.810 & 1.8 & 7.6 \\
FALCON & 0.152 & 0.303 & 0.911 & 3.5 & 6.2 \\
FALCON + FF & 0.148 & 0.177 & 0.433 & 7.0 & 18.7 \\
Proposed method (36k) & \textbf{0.063} & \textbf{0.062} & \textbf{0.140} & \textbf{70.0} & \textbf{87.5} \\
\bottomrule
\end{tabular}
\end{table*}

\begin{table*}[t]
\centering
\caption{Wheel-model ablation across 48 two-handed simulation conditions. The 20k group varies geometry and resistance with learned grasp closure. The 36k group changes both components with fixed grasp closure. Bold marks the best value within each budget.}
\label{tab:sim_wheel_models_1201}
\small
\setlength{\tabcolsep}{3.5pt}
\begin{tabular}{@{}lllrrrrr@{}}
\toprule
Iterations & Wheel geometry & Rolling resistance & Linear MAE (m/s) $\downarrow$ & Angular MAE (rad/s) $\downarrow$ & $E_r\downarrow$ & SR (0.10) (\%) $\uparrow$ & SR (0.15) (\%) $\uparrow$ \\
\midrule
20k & Cylinder & Viscous & 0.081 & 0.145 & 0.365 & 22.1 & 48.5 \\
20k & Cylinder & Load-proportional & \textbf{0.075} & 0.135 & 0.309 & 29.5 & 56.0 \\
20k & Single contact & Viscous & 0.077 & 0.092 & 0.224 & 45.5 & 71.3 \\
20k & Single contact & Load-proportional & 0.079 & \textbf{0.078} & \textbf{0.159} & \textbf{54.6} & \textbf{79.8} \\
\midrule
36k & Cylinder & Viscous & 0.076 & 0.084 & 0.202 & 50.5 & 76.2 \\
36k & Single contact & Load-proportional & \textbf{0.063} & \textbf{0.062} & \textbf{0.140} & \textbf{70.0} & \textbf{87.5} \\
\bottomrule
\end{tabular}
\end{table*}

\subsection{Controller Comparison}

In Table~\ref{tab:sim_controllers_1201}, FF reduces angular MAE
and turn-ratio error for both external controllers. FF
raises FALCON's primary success rate from 3.5\,\% to 7.0\,\%, and
raises its relaxed success rate from 6.2\,\% to 18.7\,\%.
The vendor controller sees little change in linear MAE or success.
The kinematic mapping specifies how the pelvis should move with the
handle. The remaining errors show that providing those commands alone
leaves substantial error in the resulting equipment motion.

Compared with FALCON + FF, the proposed policy reduces linear MAE
from 0.148 to 0.063\,m/s, angular MAE from 0.177 to 0.062\,rad/s,
and turn-ratio error from 0.433 to 0.140. Success increases from
7.0\,\% to 70.0\,\% at the primary threshold and from 18.7\,\% to
87.5\,\% at the relaxed threshold.

\subsection{Wheel-Model Ablation}

At 20k with learned grasp closure, changing from a cylindrical
wheel to a single-contact wheel reduces angular MAE and turn-ratio
error under either rolling resistance law
(Table~\ref{tab:sim_wheel_models_1201}). With single contact,
load-proportional resistance further reduces turn-ratio error
from 0.224 to 0.159 and improves primary success from 45.5\,\%
to 54.6\,\%. The cylinder with load-proportional resistance has
the lowest observed linear MAE among the 20k configurations.

At 36k with fixed grasp closure, changing both wheel components
together reduces linear MAE from 0.076 to 0.063\,m/s and angular
MAE from 0.084 to 0.062\,rad/s. Turn-ratio error falls from 0.202
to 0.140. Primary success increases from 50.5\,\% to 70.0\,\%.
The advantage persists at both thresholds and
narrows from 19.5 to 11.3 percentage points as the threshold is
relaxed. This comparison evaluates the combined training model.
The two budgets also differ in grasp closure.

\section{Real-World Evaluation}
\label{sec:hardware}
\label{sec:hw}

\subsection{Experimental Setup}
\label{sec:hw:setup}

We tested a manual wheelchair with solid tires and a retrofitted
22\,mm push bar at a height of 0.92\,m. The stock chair weighed
21.5\,kg. Cylinder-trained is an ablation of our training framework.
The two trained policies use one matched seed pair and differ jointly
in wheel geometry and rolling resistance. The wheelchair comparison
uses five usable tracking trials per method, payload (0, 20, and
40\,kg), and maneuver (straight, two arcs, and two turns in place).
This yields 75 trials per method and 225 in total. FALCON + FF was
evaluated separately using its own control pipeline and grasp
implementation. We also tested the trained pair on
an industrial trolley.

An equipment-mounted Apple iPhone Air gyroscope recorded angular
velocity at 100\,Hz using phyphox. We aligned those recordings to the
commands and integrated yaw rate for heading change. We estimated
steady forward speed from the G1's head-mounted Livox MID-360 3-D LiDAR.
The recordings were used to evaluate equipment motion. The learned
policy receives no equipment-motion feedback.

For the qualitative comparison, we selected trials close to each
condition mean whose snapshots fit in the camera view. We estimated
wheelchair poses and center trajectories from the robot-mounted LiDAR
by projecting 0.74\,m forward along the robot's heading under a rigid-grasp
assumption.

\begin{table*}[t]
\centering
\caption{Real-world wheelchair maneuvering with five trials per condition.
Straight travel is evaluated by mean absolute heading change
$|\Delta\theta|$ and steady forward speed (target 0.30\,m/s).
Turn columns show mean achieved-to-commanded yaw-rate ratios (target 1).
$E_r$ averages absolute turn-ratio errors computed per trial.
Bold marks the best result for each metric, based on values before rounding.
Cylinder-trained is the within-framework baseline with cylindrical
wheel contacts and viscous rolling resistance.}
\label{tab:hw}
\setlength{\tabcolsep}{6pt}
\begin{tabular}{@{}rlccccccc@{}}
\toprule
& & \multicolumn{2}{c}{Straight} & \multicolumn{2}{c}{Arc} &
\multicolumn{2}{c}{Turn in place} & All turns\\
\cmidrule(lr){3-4}\cmidrule(lr){5-6}\cmidrule(lr){7-8}
Payload (kg) & Method & $|\Delta\theta|$ ($^\circ$) &
Speed (m/s) & Left & Right & Left & Right & $E_r$\\
\midrule
0 & FALCON + FF & 63.8 & 0.209 & 1.18 & 0.57 & 1.09 & 0.72 & 0.246 \\
 & Cylinder-trained & 33.0 & 0.327 & 1.67 & 0.96 & 1.09 & 0.73 & 0.267 \\
 & Proposed & \textbf{5.1} & \textbf{0.295} & \textbf{1.08} & \textbf{1.02} & \textbf{1.00} & \textbf{0.91} & \textbf{0.054} \\
\addlinespace[2pt]
20 & FALCON + FF & 74.2 & 0.174 & 1.13 & 0.36 & \textbf{1.03} & 0.59 & 0.301 \\
 & Cylinder-trained & 33.2 & 0.322 & 1.64 & 0.91 & 0.89 & 0.68 & 0.293 \\
 & Proposed & \textbf{5.8} & \textbf{0.287} & \textbf{1.00} & \textbf{0.99} & 0.90 & \textbf{0.94} & \textbf{0.063} \\
\addlinespace[2pt]
40 & FALCON + FF & 79.2 & 0.084 & 1.08 & 0.22 & 0.86 & 0.54 & 0.366 \\
 & Cylinder-trained & 34.6 & \textbf{0.301} & 1.61 & 0.86 & 0.87 & 0.68 & 0.300 \\
 & Proposed & \textbf{6.7} & 0.273 & \textbf{0.94} & \textbf{0.89} & \textbf{0.89} & \textbf{0.92} & \textbf{0.090} \\
\midrule
All & FALCON + FF & 72.4 & 0.156 & 1.13 & 0.38 & \textbf{0.99} & 0.62 & 0.304 \\
 & Cylinder-trained & 33.6 & 0.317 & 1.64 & 0.91 & 0.95 & 0.70 & 0.286 \\
 & Proposed & \textbf{5.9} & \textbf{0.285} & \textbf{1.01} & \textbf{0.97} & 0.93 & \textbf{0.92} & \textbf{0.069} \\
\bottomrule

\end{tabular}
\end{table*}

\begin{figure*}[t]
\centering
\includegraphics[width=\textwidth]{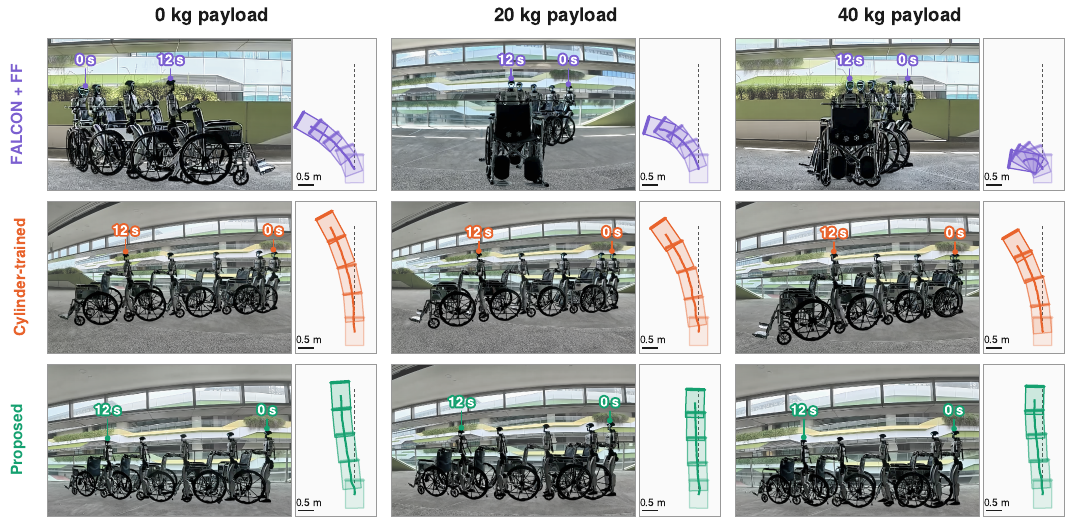}
\caption{Qualitative comparison of straight-line wheelchair maneuvering
at 0, 20, and 40\,kg under a 0.30\,m/s command for 13\,s. Each photograph
overlays five snapshots from a representative trial at 3\,s intervals, from
command onset to 12\,s. The top views show estimated wheelchair poses
(light to dark in time) and center trajectories (solid) over the same
interval. Dashed lines show the commanded paths. The proposed policy
maintains directional accuracy and forward progression more consistently
across the tested payloads.}
\label{fig:hw:qual_straight}
\end{figure*}

\begin{table*}[t]
\centering
\caption{Real-world trolley tracking at 0 and 40\,kg, with five trials per
condition. Heading is signed mean $\pm$ SD, and turn ratios target 1.
$|\Delta\theta|$ is mean absolute heading change and $E_r$ is mean
absolute turn-ratio error. Bold indicates the best displayed result
for each metric at each payload.}
\label{tab:trolley}
\setlength{\tabcolsep}{6pt}
\begin{tabular}{@{}rlcccccccc@{}}
\toprule
& & \multicolumn{3}{c}{Straight} & \multicolumn{2}{c}{Arc} &
\multicolumn{2}{c}{Turn in place} & All turns\\
\cmidrule(lr){3-5}\cmidrule(lr){6-7}\cmidrule(lr){8-9}
kg & Controller & $\Delta\theta$ ($^\circ$) & $|\Delta\theta|$ ($^\circ$) &
Sway ($^\circ$) & Left & Right & Left & Right & $E_r$\\
\midrule
0 & Cylinder-trained & $+23.1\pm2.9$ & 23.1 & 0.82 & 1.64 & \textbf{1.14} & 1.26 & 0.93 & 0.284 \\
 & Proposed & $-5.9\pm1.8$ & \textbf{5.9} & \textbf{0.62} & \textbf{1.05} & \textbf{1.14} & \textbf{1.03} & \textbf{1.00} & \textbf{0.058} \\
\addlinespace[2pt]
40 & Cylinder-trained & $+13.8\pm3.7$ & \textbf{13.8} & 0.78 & 1.54 & 1.04 & 1.25 & 0.85 & 0.249 \\
 & Proposed & $-27.3\pm2.6$ & 27.3 & \textbf{0.65} & \textbf{0.88} & \textbf{0.99} & \textbf{0.88} & \textbf{0.98} & \textbf{0.074} \\
\bottomrule

\end{tabular}
\end{table*}

\subsection{Wheelchair Maneuvering}
\label{sec:hw:falcon}
\label{sec:hw:wheel}

FALCON + FF drifted during straight travel and turned substantially
more slowly to the right than to the left (Table~\ref{tab:hw}).
At 40\,kg, it reached 28\,\% of the commanded forward speed and
22\,\% of the commanded right-arc yaw rate. The proposed policy
reached 91\,\% and 89\,\%, respectively. Kinematic feedforward
accounts for the handle's motion during steering, yet the resulting
equipment motion remained sensitive to payload and direction.

Although both trained policies maintained forward speeds close to
the command, the proposed policy achieved smaller heading changes
across all three payloads and more accurate left-arc tracking.
Fig.~\ref{fig:hw:qual_straight} illustrates the importance of
directional accuracy in addition to forward-speed tracking.
Across payloads, the proposed policy
achieved a mean absolute heading change of 5.9$^\circ$ and a mean
absolute turn-ratio error of 0.069. These errors were 91.9\,\% and
77.4\,\% lower than for FALCON + FF, and 82.5\,\% and 75.9\,\% lower
than for Cylinder-trained. The within-framework comparison evaluates
the combined wheel-model change.

Fig.~\ref{fig:hw:qual_straight} illustrates these differences in
straight travel. Cylinder-trained maintains forward progression with
persistent heading drift. FALCON + FF deviates farther and travels
less under heavier loads. The proposed policy stays closer to the
commanded path at each tested payload. The top views provide a common
spatial reference across camera viewpoints.

\subsection{Cross-Equipment Evaluation}
\label{sec:hw:trolley}

The industrial trolley has a flat deck, two fixed wheels at the
handle end, and two swivel casters at the opposite end. Both policies
used the wheelchair weights without fine-tuning, with the hand-span
input set to 0.48\,m. Training included geometries of this type.
We compare 100 trials at the two matched payloads, 0 and 40\,kg.

The proposed policy tracked turns more closely at both matched
payloads, reducing the mean turn error from 0.266 to 0.066
(Table~\ref{tab:trolley}). The cylinder-trained policy consistently
over-turned in left arcs on both platforms (Tables~\ref{tab:hw} and~\ref{tab:trolley}).
While straight-line accuracy varied with payload and equipment, the
improvement in turn tracking was consistent across both platforms.
Relative to Cylinder-trained, the proposed policy reduced mean absolute
turn-ratio error by approximately 76\,\% on the wheelchair and
75\,\% on the trolley.

\begin{figure}[t]
  \centering
  \includegraphics[width=\columnwidth]{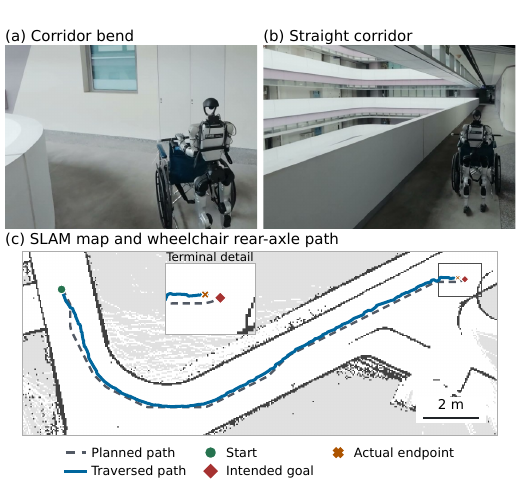}
  \caption{Preliminary goal-directed wheelchair maneuvering with a
  20\,kg payload. (a)~Maneuvering around a corridor bend.
  (b)~Navigation along a straight corridor. (c)~Planned path and complete
  localization-based wheelchair rear-axle trajectory on the SLAM map.
  The inset shows the intended goal and the actual endpoint.}
  \label{fig:hw:nav-demo}
\end{figure}

To demonstrate the applicability of the proposed policy to autonomous
navigation, we integrated it with ROS~2 Nav2 for goal-directed wheelchair
maneuvering. Using a prebuilt SLAM map and onboard localization, Nav2
planned a path to an operator-selected goal and supplied equipment
velocity commands to the learned policy without modifying its observation
inputs. The robot successfully maneuvered the wheelchair carrying a
20\,kg payload over approximately 18.6\,m along curved and straight
corridor segments (Fig.~\ref{fig:hw:nav-demo}), stopping near its
planned endpoint. The demonstration illustrates how the learned
policy can execute motion commands generated by an autonomous
navigation system.

\section{Discussion}
\label{sec:discussion}

\subsection{Equipment-Level Tracking}

Feedforward accounts for the nominal motion of the handle during
steering. The wheelchair comparison shows that substantial heading
drift and under-turning can persist with this mapping, especially
under load. Equipment-aware training lets the policy learn stepping
and steering from the equipment motion that results from contact.
The external comparison covers complete pipelines with different
grasps and command interfaces. The matched hardware comparison tests
the combined change in geometry and resistance within one framework.

\subsection{Wheel Modeling and Transfer}

Opposing rim forces (Fig.~\ref{fig:method}(b)) help explain
how cylinder contacts can increase resistance to yaw.
The cylinder-trained policy may learn to compensate for that
additional resistance, which would be consistent with its repeated
left-arc over-turning across platforms. Tire scrub and caster alignment can also affect steering. The
reference simulator simplifies these interactions, so its tracking
errors need not match the directional errors on hardware.

The proposed policy improved turn tracking across both platforms,
whereas straight-line accuracy was more dependent on equipment and
payload. In particular, the proposed policy exhibited greater heading
drift on the trolley at 40\,kg despite its improved directional
accuracy on the wheelchair. These results highlight the importance
of evaluating both straight and turning maneuvers when transferring
learned policies across wheeled equipment.

\section{Conclusion}
\label{sec:conclusion}

We developed an equipment-aware whole-body policy that learns from
simulated hand--handle interaction and equipment-velocity tracking
rewards. The deployed policy uses robot-side inputs and equipment
commands without equipment-motion feedback. By varying wheel geometry
and rolling resistance in simulation, we examined how both choices
shape learned steering. Changing them together reduced mean absolute
turn-ratio error by about 76\,\% on the wheelchair and 75\,\% on
the trolley without policy fine-tuning. Straight-travel accuracy
depended on the equipment. These results motivate measuring how the
equipment moves, even when the commanded forward speed is achieved.
The hardware comparisons used one matched training-seed pair on
level floors with operator-initialized grasps. Future work will
investigate adaptation to different equipment and grasp conditions
and combine autonomous handle acquisition, navigation, and collision
avoidance for equipment transport.

\bibliographystyle{IEEEtran}
\bibliography{refs}

\end{document}